\documentclass[10pt,letterpaper]{article}

\newcommand{\BrandDigit}[1]{#1}
\newcommand{\ShortTitle}{E\BrandDigit{5}prit}
\newcommand{\PaperTitle}{\ShortTitle: Explore, Envision, Execute, Evaluate,\TitleBreak
  and Evolve in 4D for Robot-Use Agents}
\newcommand{\TitleBreak}{\texorpdfstring{\\}{ }}
\newcommand{\SupplementSubtitle}{---Supplementary Materials---}
\newcommand{\Keywords}{Embodied AI, Robot-Use Agent, Recursive Self-Improvement, 4D World-Action Modeling}

\usepackage{microtype}
\usepackage{graphicx,booktabs,subcaption}
\usepackage{amsmath,mathtools,amsthm}
\usepackage[safe]{tipa} 

\usepackage{e5prit}
\LogoHeaderfalse
\newcommand{\ProjectMark}{\includegraphics[height=23pt]{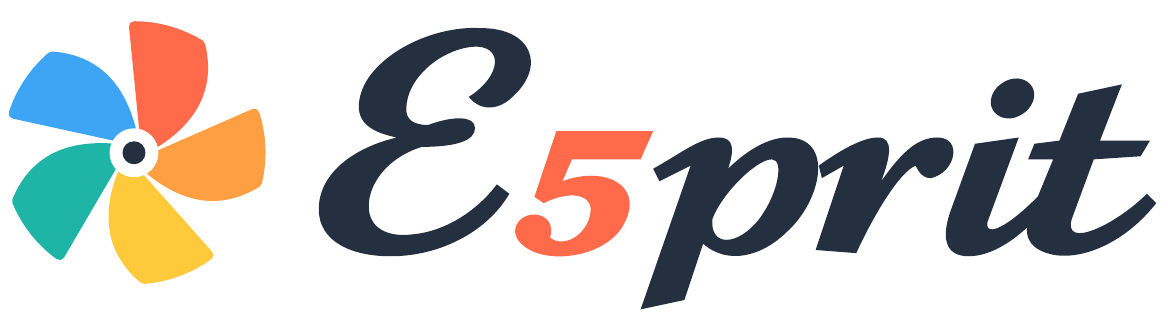}}
\newcommand{\BrandRow}{%
  \makebox[\linewidth][s]{%
  \Logo{\includegraphics[height=24pt]{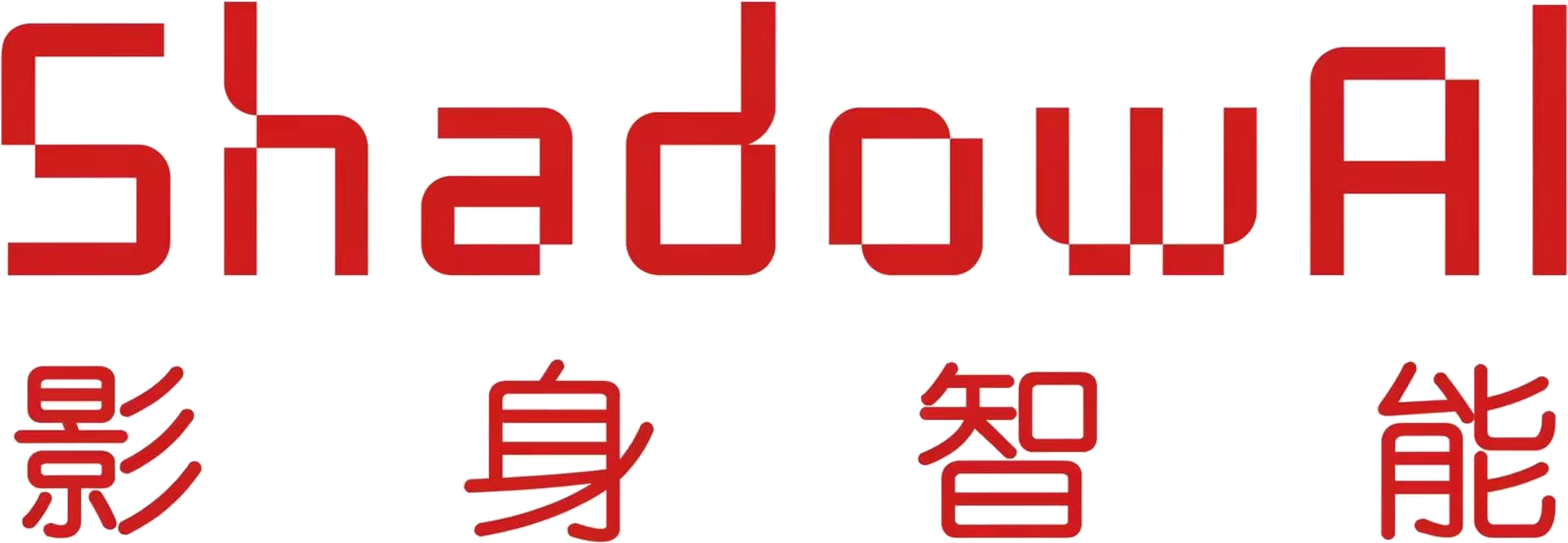}}\hfill
  \Logo{\includegraphics[height=24pt]{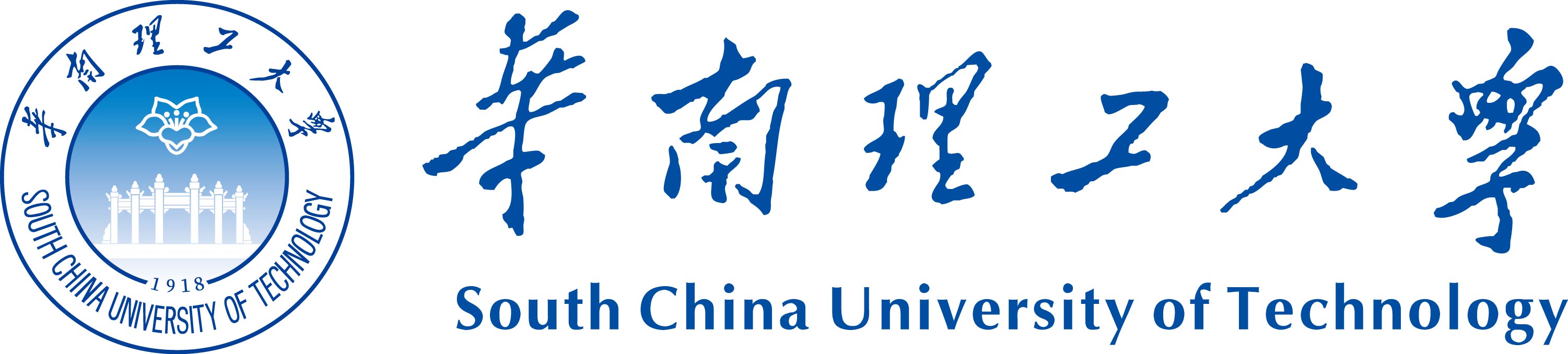}}\hfill
  \Logo{\includegraphics[height=24pt]{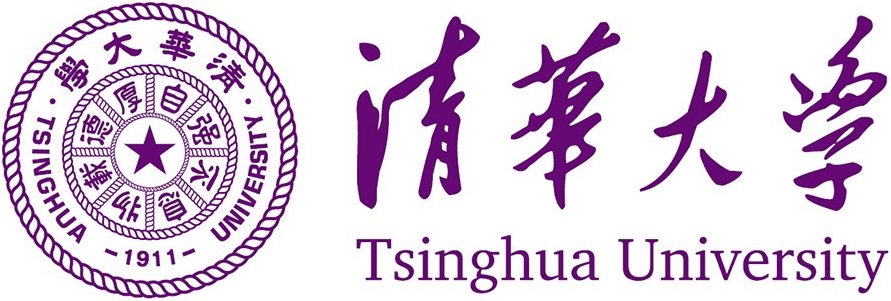}}\hfill
  \Logo{\includegraphics[height=24pt]{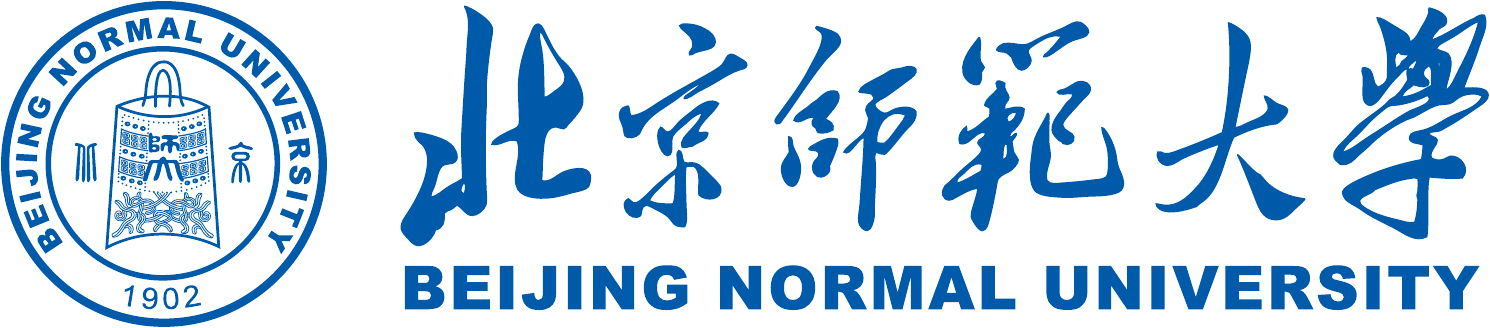}}\hfill
  \Logo{\includegraphics[height=24pt]{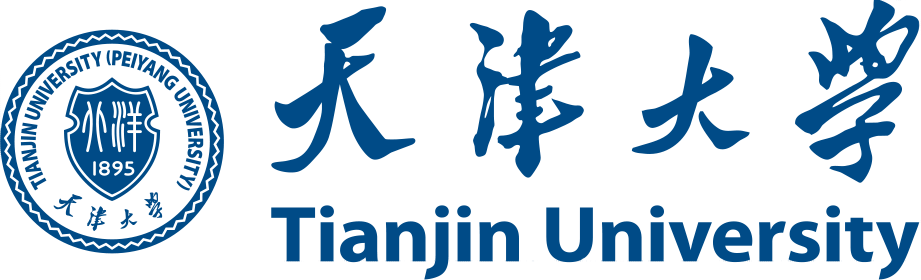}}}%
}
\newcommand{\Institutions}{%
  \Institute{1}{ShadowAI}\FrontGap
  \Institute{2}{South China University of Technology}\FrontGap
  \Institute{3}{Tsinghua University}\\
  \Institute{4}{Beijing Normal University}\FrontGap
  \Institute{5}{Tianjin University}%
}
\newcommand{\PDFAuthors}{Lingwei Dang, Yang Liu, Hanzhang Tu, Tianshun Han, Zhenhao Zhang, Ying Chai, Zhanfeng Liao, Jiajun Zhang, Chenghong Li, Rong Zhang, Hongwen Zhang, Yuxiang Zhang, Wenbin Ning, Kaida Shi, Pang Xiao, Yibing Zhou, Wei Min, Yebin Liu, Qingyao Wu}
\newcommand{\AuthorList}{%
  \Name{Lingwei Dang}{1,2,3,*}\FrontGap
  \Name{Yang Liu}{1,*}\FrontGap
  \Name{Hanzhang Tu}{3}\FrontGap
  \Name{Tianshun Han}{3}\FrontGap
  \Name{Zhenhao Zhang}{3}\\
  \Name{Ying Chai}{3}\FrontGap
  \Name{Zhanfeng Liao}{3}\FrontGap
  \Name{Jiajun Zhang}{3}\FrontGap
  \Name{Chenghong Li}{3}\FrontGap
  \Name{Rong Zhang}{3}\\
  \Name{Hongwen Zhang}{4}\FrontGap
  \Name{Yuxiang Zhang}{5}\FrontGap
  \Name{Wenbin Ning}{1,*}\FrontGap
  \Name{Kaida Shi}{1}\FrontGap
  \Name{Pang Xiao}{1}\\
  \Name{Yibing Zhou}{1}\FrontGap
  \Name{Wei Min}{1}\FrontGap
  \Name{Yebin Liu}{3,\dagger}\FrontGap
  \Name{Qingyao Wu}{2,\dagger}%
}
\newcommand{\AuthorNotes}{\(^{*}\)Work done during an internship at ShadowAI.\\ \(^{\dagger}\)Corresponding authors.}
\newcommand{\PaperDate}{December 25, 2026}
\newcommand{\Homepage}{https://e5prit.github.io}

\usepackage[capitalize,noabbrev]{cleveref}
\usepackage{colortbl}\usepackage{multirow}
\usepackage{listings}
\usepackage{tcolorbox}
\tcbuselibrary{breakable,skins}
\definecolor{CodeBack}{HTML}{F8F8FB}\definecolor{CodeString}{HTML}{B4532A}\definecolor{CodeName}{HTML}{1757AC}\definecolor{CodeMuted}{HTML}{8A8D99}
\newtcolorbox[auto counter,crefname={Box}{Boxes}]{excerpt}[2]{enhanced,breakable,label={#2},
  title={Box~\thetcbcounter\enspace #1},fonttitle=\footnotesize\bfseries,coltitle=ThemeColor!85!black,colbacktitle=TableTint,
  colback=CodeBack,colframe=ThemeColor!36!white,boxrule=.5pt,arc=2pt,boxsep=0pt,left=4pt,right=3pt,top=2pt,bottom=2pt,
  toptitle=3pt,bottomtitle=3pt,before skip=10pt plus 2pt,after skip=10pt plus 2pt}
\lstdefinestyle{excerpt}{basicstyle=\fontencoding{T1}\ttfamily\fontsize{6.8}{8.6}\selectfont\color{black!88},columns=fullflexible,keepspaces,upquote,
  showstringspaces=false,breaklines,breakatwhitespace,numbers=left,numberstyle=\fontsize{5.2}{8.6}\selectfont\color{CodeMuted},
  numbersep=5pt,xleftmargin=10pt,aboveskip=0pt,belowskip=0pt,literate={[...]}{{\textcolor{CodeMuted}{[...]}}}5}
\lstdefinestyle{prompt}{style=excerpt,breakindent=0pt,
  moredelim=[l][\bfseries\color{ThemeColor}]{\#\#},moredelim=[s][\color{CodeName}]{`}{`},moredelim=[s][\color{CodeString}]{\{}{\}}}
\lstdefinestyle{python}{style=excerpt,language=Python,breakindent=12pt,keywordstyle=\bfseries\color{ThemeColor},
  stringstyle=\color{CodeString},commentstyle=\itshape\color{CodeMuted},
  emph={verify_position,transfer,observe,sync_scene,select_arm,move,gripper,measured_grippers,check_grasp,attach,fk},emphstyle=\color{CodeName}}
\providecolor{ThemeColor}{HTML}{54408E}
\colorlet{TableTint}{ThemeColor!17!white}
\newcommand{\TableGroup}[2]{\multicolumn{#1}{>{\columncolor{TableTint}}l}{\emph{#2}} \\}
\definecolor{OursTint}{HTML}{E6F4FB}
\newcommand{\OursRow}[1]{\multicolumn{#1}{>{\columncolor{OursTint}}l}{} \\[-\normalbaselineskip]}

\theoremstyle{definition}

\begin{document}
\twocolumn[\vspace*{\topskip}\maketitle
\providecommand{\pending}[1]{\textcolor{red}{[#1]}}
\begin{abstract}
Robot-use agents (RUAs) express task knowledge as editable programs, but they lack a reliable way to anticipate and verify the physical consequences of their actions.
As a result, they either keep a large language model (LLM) in the loop throughout execution, which is costly, or deploy frozen programs that can recover only from failures foreseen in advance.
We argue that an agent should think only when its program can no longer proceed reliably, which requires evaluating each action both before and after execution.
The key challenge is to establish a unified 4D physical representation in which the predicted and the actual outcomes can be evaluated under the same physical criteria.
We present E5prit, a 4D-aware RUA framework that addresses this challenge with a 4D world action model (WAM).
The 4D WAM jointly generates an action and predicts the resulting 4D state of the scene, in the same metric space as the actual state reached after execution.
On this shared representation, we define the 4D contract, a set of physical criteria that each step of the program must satisfy.
A Critic checks the contract on the predicted outcome before execution and on the actual outcome afterward, which allows the agent to reject actions likely to fail and to identify both execution failures and prediction errors.
The LLM is thus invoked only when the program cannot resolve a violation on its own.
These violations further drive recursive self-improvement (RSI), through which E5prit turns the experience gained from task execution into reusable skills and knowledge across episodes and tasks.
Both with and without RSI, E5prit achieves state-of-the-art performance on RoboDojo.
\end{abstract}
\vspace{16pt}]
\PrintAuthorNotes

\providecommand{\pending}[1]{\textcolor{red}{[#1]}}

\section{Introduction}
\label{sec:intro}

\begin{figure*}[t]
  \centering
  \includegraphics[width=.98\textwidth]{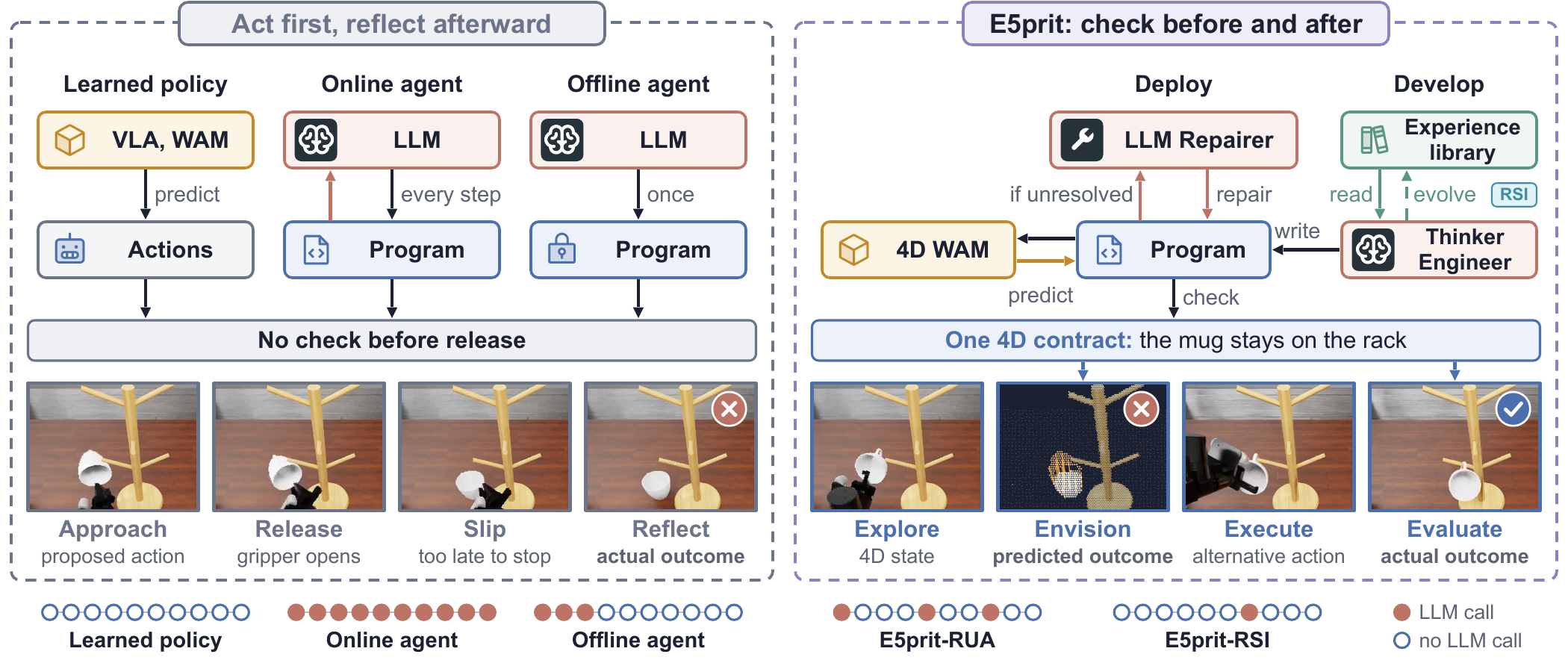}
  \caption{\textbf{When to think, illustrated by hanging a mug.} \emph{Left:} existing paradigms learn that the mug falls only after releasing it, whether they use no LLM, call it at every step, or call it only during development. \emph{Right:} E5prit uses a 4D WAM to predict the outcome of an action, and checks the same 4D contract on this predicted outcome before execution and on the actual outcome afterward. Here, the predicted fall violates the contract (cross), so the action is rejected, and an alternative action succeeds (check mark). A Thinker and an Engineer write the program from the experience library, which only E5prit-RSI evolves, and a Repairer is called when the program cannot resolve a violation. \emph{Bottom:} both E5prit-RUA and E5prit-RSI call the LLM only when needed. E5prit-RUA writes its program online, whereas E5prit-RSI starts from programs evolved across episodes and tasks, and thus needs the LLM less often. Images and timelines are schematic.}
  \label{fig:teaser}
\end{figure*}

Robot manipulation has advanced mainly through policies learned from demonstrations. 
Vision-language-action (VLA) models bring semantic knowledge to robotic manipulation~\citep{rt2,openvla,pi05,pi1}, and world action models (WAMs) add foresight by jointly predicting future states and actions~\citep{dreamzero,gnomon4d}. 
Their knowledge, however, remains encoded in model weights, making it difficult to inspect or revise. 
Robot-use agents (RUAs) instead use large language models (LLMs) to generate programs that invoke perception and motion tools and to refine them through execution feedback~\citep{codeaspolicies,agentaspolicy,hexashell,pyruareal}. 
Their task knowledge is explicit and editable, but they lack the physical foresight of WAMs and must act first and reflect afterward.

Post-hoc evaluation can be too late in robotic manipulation, as a cup may topple the moment it is released even when the gripper has reached its target pose. 
Online RUAs respond to such failures by keeping an LLM in the loop throughout execution~\citep{agentaspolicy,heronworldrua}, and therefore pay for inference even when everything goes as planned. 
Offline RUAs eliminate this cost by reasoning only during development and deploying frozen programs~\citep{harnesspai,pyruareal,bennufork}, but these programs can recover only from failures foreseen in advance. 
Reasoning is thus indispensable during execution but wasteful at every step, which raises a central question: \textbf{when should an agent think?} \cref{fig:teaser} contrasts the answers of existing paradigms with ours.

A natural answer is to think only when the program can no longer proceed on its own.
Because post-hoc evaluation can be too late, recognizing this moment requires checking an action both before and after execution.
Existing approaches each cover only part of this need.
Code-based monitors check the current scene against task rules, so they can anticipate a failure only if its warning signs are written in advance~\citep{codeasmonitor,tripwire}.
Static geometric previews test motions before execution, but only for reachability and collisions, not for physical interactions~\citep{heronworldrua,unimapx}.
WAMs can predict the outcome of such interactions, but most do so in pixels~\citep{dreamzero,cosmospolicy}, where distances do not directly correspond to physical ones~\citep{unitas}, and those that predict 3D motion use it mainly to generate actions rather than to judge them~\citep{pointwam,unitas,gnomon4d}.
The key missing piece is a unified physical representation in which the predicted and the actual outcomes can be evaluated under the same physical criteria.

A 4D state provides this representation.
It records where each object is in 3D and how it moves over time, whether this motion is predicted by a model or measured by cameras.
Just as code gives LLMs a common form for understanding, generation, and action~\citep{codeact,omnisyntax,qwensvg}, a 4D state gives robots a common form for prediction and measurement.
The agent can thus apply \textbf{the same physical criterion} to the predicted outcome before execution and to the actual outcome afterward.
Consider placing a cup.
Before release, the agent checks whether the cup stays upright along its predicted trajectory, and rejects an unstable placement while the cup is still in the gripper.
After release, it applies the same check to the actual trajectory.
If the cup tips over despite a favorable prediction, this check reveals both the failed placement and the prediction error.
Neither check requires LLM inference, so the agent can reserve reasoning for the cases that its program cannot resolve.

Based on this insight, we propose a novel RUA framework named \textbf{E5prit}\footnote{Pronounced \textipa{/es"pri:/}, the name is inspired by the French word \emph{esprit}, meaning ``cleverness''. It symbolizes the cleverness we hope to bring to robots: to foresee before acting, to think only when needed, and to learn from experience. The ``5'' denotes the five stages, each beginning with ``E''.}, which consists of five stages: \emph{explore}, \emph{envision}, \emph{execute}, \emph{evaluate}, and \emph{evolve}.
At its core is the \emph{4D contract}, a set of physical criteria that each step must satisfy, such as keeping the cup upright.
Within an episode (\cref{fig:teaser}, right), an executable program calls perception tools to explore the scene and build a persistent 4D state.
It then queries a \emph{Predictor} to envision the outcome of a proposed action.
The Predictor is a 4D WAM, which jointly generates an action chunk and the resulting 3D motion of the scene.
A \emph{Critic} checks this prediction against the contract, and the program executes the proposed action only if it passes.
Otherwise, the program turns to an alternative, such as a motion primitive computed from measured geometry.
Since predictions are not always correct, the Critic then evaluates the actual outcome against the same contract.
If the program cannot resolve a violation on its own, the agent calls an LLM, which acts as a \emph{Repairer} to diagnose the failure and repair the step.

The first four stages already form a complete agent, which we call \textbf{E5prit-RUA}.
It attempts each task directly, without practicing it beforehand.
In each episode, the agent starts from the same fixed \emph{experience library} of general rules and skills, writes a program online, and calls tools to execute it.
It recovers from failures and reuses working code for repeated or similar steps within the episode, but carries nothing over to the next one.
On RoboDojo~\citep{robodojo}, E5prit-RUA achieves a score of 97.77, surpassing the previous state of the art without practice, HERON-WorldRUA~\citep{heronworldrua} (85.87).

A repair made by the LLM, however, benefits only the current episode, and the same failure would call for the same reasoning in the next.
When a robot can practice before deployment, such repairs can be made permanent.
For this setting, we introduce \textbf{E5prit-RSI}, which adds the \emph{evolve} stage to enable recursive self-improvement (RSI) across episodes and tasks.
Because a violated contract shows which object and relation failed and when, a \emph{Thinker} can propose targeted revisions, which \emph{Engineers} turn into candidate programs.
Programs that pass held-out validation are stored in the experience library, together with the skills and hardware properties learned along the way.
After practice, the programs are frozen and achieve a score of 94.78, surpassing HexaShell~\citep{hexashell} (89.80), the previous best among methods that also practice on the benchmark.
At deployment, E5prit-RSI rarely needs to call the LLM, as most of the reasoning is now stored in programs that can be executed and checked.

In summary, our contributions progress from representation to verification to evolution:
\begin{itemize}
  \item \textbf{4D representation and 4D WAM.} We represent the scene as a metric 4D state and propose a 4D WAM that jointly generates an action and predicts the resulting 4D state. The predicted and the actual outcomes thus lie in the same metric space.
  \item \textbf{Contract-based verification and execution.} On this representation, we define the 4D contract and check it on the predicted outcome before execution and on the actual outcome afterward. A generated action is executed only if its prediction satisfies the contract, and the LLM is called only when the program cannot resolve a violation.
  \item \textbf{Experience library and recursive evolution.} We organize experience into a library of five layers, which range from general skills to task-specific programs. Through recursive self-improvement, the agent diagnoses contract violations and writes validated revisions back into this library, and thus improves across episodes and tasks.
\end{itemize}
On RoboDojo, E5prit sets a new state of the art both without and with practice on the benchmark.

\section{Related Work}
\label{sec:related}

\paragraph{Representations for robot manipulation.}
Representations for manipulation increasingly capture both the geometry and the motion of a scene.
Geometry enters policies through point clouds~\citep{dp3}, spatial features~\citep{spatialvla,spatialforcing}, and geometric backbones~\citep{gam}, building on advances in feed-forward reconstruction~\citep{vggt,pi4} and geometric latent spaces~\citep{gae}.
Motion is modeled with Gaussian action fields~\citep{gaf}, 3D flow and tracks~\citep{dream2flow,track4action}, and hand--object trajectories~\citep{openhoi,svimo,harmohoi}, while latent world models predict the future in a learned feature space~\citep{dinowm,vjepa2,leworldmodel,vlajepa,jepawam}.
These representations describe how a scene looks and moves, but they do not state what a task requires of it.
VoxPoser and ReKep make such requirements explicit as 3D value maps and keypoint constraints composed by large models~\citep{voxposer,rekep}.
However, both methods use these requirements only to plan robot motion, and neither predicts how an object will behave once it is released.
E5prit instead expresses task requirements as a 4D contract on metric 4D states, whose future is predicted by a 4D WAM.
The same contract therefore applies to both the predicted and the actual outcomes.

\paragraph{Vision-language-action and world action models.}
VLAs map observations and instructions directly to actions~\citep{rt2,openvla,pi0}, and continue to improve in generalization, long-horizon reasoning, and spatial understanding~\citep{pi05,pi07,xiaomirobotics1,pi1,sla}.
WAMs also learn to predict how the scene will evolve, typically as future video~\citep{uwm,motus,cosmospolicy,dreamzero,gigaworldpolicy,openwam,internw0delta,vpp2}, and sometimes together with optical flow~\citep{flowwam}, affordances~\citep{affordancewam}, or code~\citep{aw0}.
Recent models further incorporate 3D structure and motion, either as prediction targets~\citep{tesseract,xwam,rynnworld4d,pointwam,unitas,gnomon4d,gafwam} or as training signals~\citep{gem4d,wam4d,4dwam}.
How to use such predictions during execution, however, remains an open question.
Fast-WAM performs competitively without predicting the future at test time, suggesting that prediction mainly benefits training~\citep{fastwam}.
Other methods use predictions at test time to score or optimize candidate actions~\citep{fact,pointworld}, or to trigger replanning when observations depart from the imagined future~\citep{whentotrustimagination}.
Yet the best-scoring candidate may still fail, and a departure becomes visible only after execution has begun.
E5prit also uses prediction to judge actions, and rejects an action before execution if its predicted outcome violates the task requirements.

\paragraph{Robot-use agents and recursive self-improvement.}
LLMs first guided robots by selecting learned skills~\citep{saycan,innermonologue} and later by writing executable programs~\citep{codeaspolicies}.
Recent RUAs keep the LLM in the loop to revise these programs from execution feedback~\citep{agentaspolicy,unexpectedrobotpolicy,openrua,justrua}.
Some of them call frozen VLAs for contact-rich steps~\citep{harnessvla} or post-train the agent for real-time use~\citep{fastrua,pyruacoder}.
A second line of work pursues RSI to retain experience across episodes~\citep{surveyrsiphysicalai,hexashell}.
It follows general agents that accumulate skills and lessons~\citep{reflexion,voyager} or evolve their own code~\citep{alphaevolve,darwingodelmachine}.
Robot agents in this line turn practice into reusable skills~\citep{aspire,exploreexecuteevolve,embodiedrsi,embodiedevo} or into programs that are frozen for deployment~\citep{harnesspai,pyruareal,pyruadex,bennufork}, and some practice in simulation before real-world deployment~\citep{cleo,narcissus}.
Two problems remain open.
The first is how an agent recognizes that its program is no longer sufficient.
Geometric previews examine a motion before execution but not the physical interaction that follows~\citep{heronworldrua,unimapx}, whereas code-based monitors examine only what has already been observed~\citep{codeasmonitor,tripwire}.
Ora learns when to think~\citep{ora}, but its criterion remains implicit in the model weights.
The second is how an agent learns reliably across episodes, since it must diagnose why an attempt failed~\citep{reflect} and avoid overfitting to a single task or its verifier~\citep{taskorverifier,roborsibench}.
E5prit addresses both problems with the same 4D contract.
Within an episode, a violation that the program cannot resolve tells the agent when to call the LLM.
Across episodes, the recorded violations show which object and relation failed and when, and thus guide the revision of programs and shared skills.

\section{Method}
\label{sec:method}

\begin{figure*}[t]
  \centering
  \includegraphics[width=\textwidth]{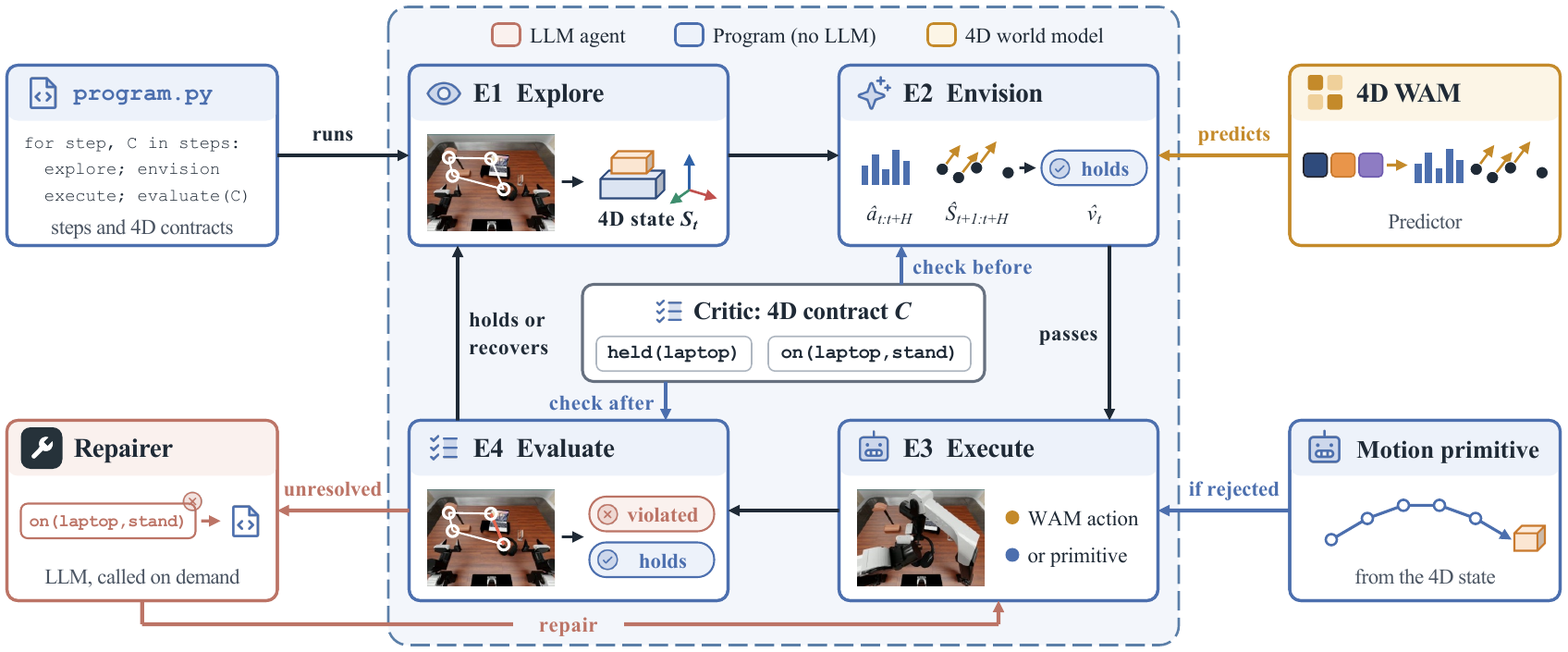}
  \caption{\textbf{The program loop of E5prit within an episode.} Colors show who acts: LLM agents (red), programs that run without an LLM (blue), and the 4D world model (gold). The program explores the scene to update its 4D state, envisions the outcome of an action with the 4D WAM, executes an action, and evaluates the actual outcome. The Critic checks the same 4D contract on the predicted outcome before execution and on the actual outcome afterward. The program executes the action generated by the WAM only if the prediction passes, and otherwise a motion primitive. If the actual outcome violates the contract and the program cannot recover, it calls a Repairer. E5prit-RUA and E5prit-RSI run the same loop. Images are schematic.}
  \label{fig:framework}
\end{figure*}

E5prit acts through executable programs, predicts the outcome of an action with a 4D WAM, and checks the predicted and the actual outcomes against the same 4D contract (\cref{fig:framework}). We first define programs, 4D states, and contracts (\cref{sec:prelim}). We then describe how the 4D WAM predicts an outcome (\cref{sec:wam}), how the two verdicts drive the five stages (\cref{sec:five}), and how E5prit is developed and deployed (\cref{sec:develop}).

\subsection{Preliminaries}
\label{sec:prelim}

\paragraph{Code as policy.}
A robot receives an instruction $\ell$ and, at each time $t$, an observation $o_t$ of calibrated multi-view RGB images and proprioception. A robot-use agent acts through an executable program $\pi$~\citep{codeaspolicies}, which calls the skills, tools, and learned models in a library $\mathcal{L}$. The program can also hand control to an LLM $M$, whose weights stay fixed. With $g_t\in\{0,1\}$ denoting whether the LLM is called,
\begin{equation}
  a_t =
  \begin{cases}
    \pi(o_{\le t}, \ell;\, \mathcal{L}) & \text{if } g_t = 0,\\
    M(o_{\le t}, \ell;\, \mathcal{L})   & \text{if } g_t = 1.
  \end{cases}
  \label{eq:policy}
\end{equation}
Online RUAs fix $g_t=1$ and offline RUAs fix $g_t=0$. 
We instead decide $g_t$ during execution, with success as the first priority and fewer LLM calls as the second.

\paragraph{4D states and contracts.}
To set $g_t$, the agent must know whether the task is going as planned. It therefore maintains a \emph{4D state} $S_t$, a scene graph that records the position, size, and motion of each task object in a fixed world frame, together with a confidence. Objects stay in $S_t$ even when they are occluded: a grasped object moves with the gripper, and any other object keeps its last position with decreasing confidence. Deformable and articulated objects are represented by tracked points. We call $S_t$ the \emph{rule-based} 4D state, because the program updates it from measurements with fixed rules and without the WAM.

A \emph{4D contract} $C$ states what each step of the program must achieve. It is a set of metric relations on $S_t$, each with its own tolerance and time span, such as \texttt{on(laptop,\,stand)} after release (\cref{fig:framework}). Relations from earlier steps remain in the contract, so that later steps do not undo them. A \emph{Critic} checks the contract in code and returns a verdict on a sequence of states $S$:
\begin{equation}
  v(C;S) =
  \begin{cases}
    \text{holds}     & \text{if all relations are met},\\
    \text{violated}  & \text{if any relation fails},\\
    \text{undecided} & \text{otherwise}.
  \end{cases}
  \label{eq:verdict}
\end{equation}
A relation fails only if it is broken for several consecutive states, and the verdict is undecided when an object cannot be located with confidence. An LLM writes the contracts together with the program, but checking them needs no LLM and can thus run at every step.

\begin{figure*}[t]
  \centering
  \includegraphics[width=\textwidth]{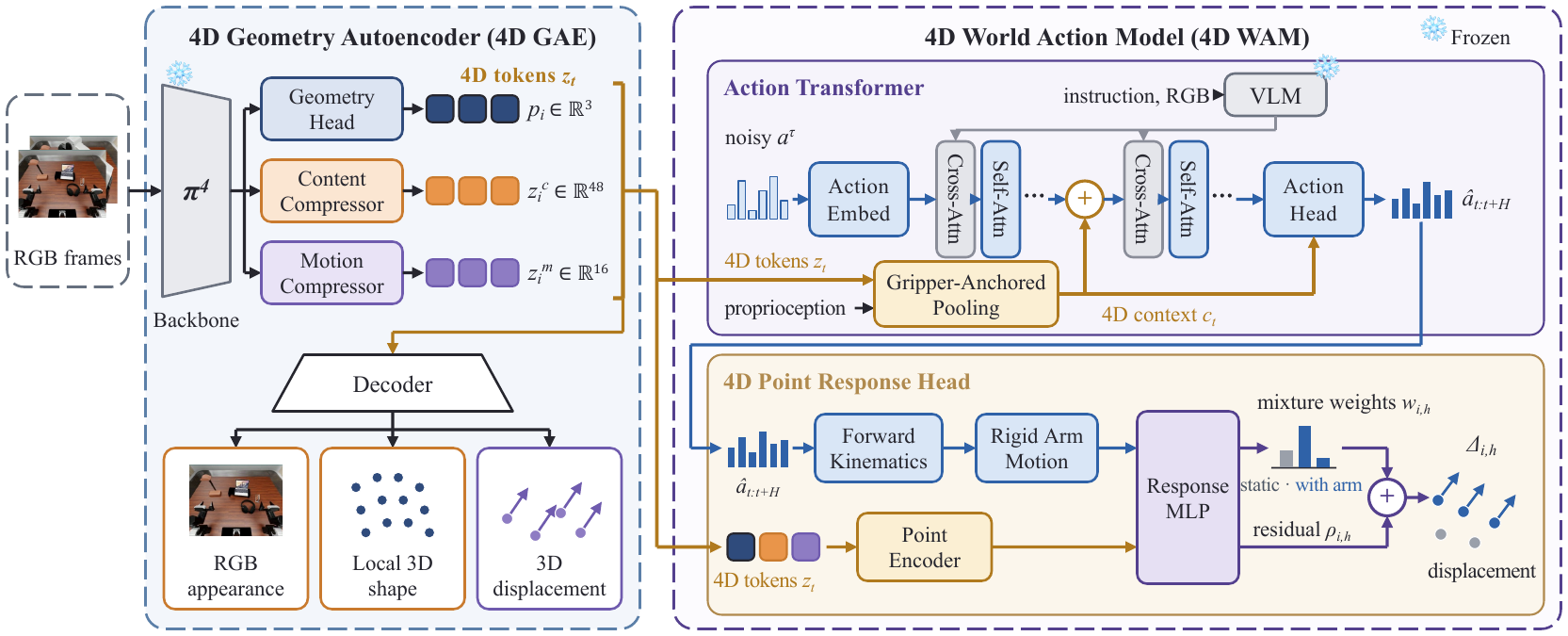}
  \caption{\textbf{Architecture of the 4D GAE and the 4D WAM.} \emph{Left:} the 4D GAE turns the features of a frozen $\pi^4$ backbone into 4D tokens. A geometry head gives the metric 3D position of each token, and two compressors give its content and motion latents. A decoder reconstructs appearance, local shape, and displacement from them. \emph{Top right:} the 4D WAM pools the tokens around the two grippers into a 4D context (gold) and adds it to an action transformer (blue), which alternates cross-attention to a frozen VLM with self-attention and denoises the action chunk. \emph{Bottom right:} the 4D point response head converts the predicted chunk into the rigid motion of the arms by forward kinematics. For every token, it then predicts mixture weights over staying static and moving with an arm, and adds a residual to obtain the displacement.}
  \label{fig:wam}
\end{figure*}

\subsection{4D World Action Model}
\label{sec:wam}

To check an action before execution, the agent must predict its outcome in the same form as the measured state. We use two models for this purpose. A 4D geometry autoencoder (4D GAE) encodes images into compact tokens with metric 3D positions, and a lightweight 4D WAM predicts how these tokens move as the robot acts (\cref{fig:wam}).

\paragraph{4D GAE.}
The 4D WAM needs a latent space that is compact enough to generate and decodes into both geometry and motion. Geometry foundation models such as $\pi^4$~\citep{pi4} recover both, but their features are high-dimensional and built for perception. GAE~\citep{gae} compresses such features, but decodes only geometry and appearance. Our 4D GAE adds motion and separates where a surface is, what it looks like, and how it moves.

Given recent multi-view RGB frames, we compress the features of a $\pi^4$ backbone into $N_z$ tokens, one per image patch:
\begin{equation}
  z_t = \bigl\{(p_i,\, z^{c}_i,\, z^{m}_i)\bigr\}_{i=1}^{N_z},
  \label{eq:gae}
\end{equation}
where $p_i\in\mathbb{R}^3$ is the position of the patch in the world frame, averaged from the metric 3D points that the backbone predicts for its pixels, and $z^{c}_i\in\mathbb{R}^{48}$ and $z^{m}_i\in\mathbb{R}^{16}$ are latent features of its content and motion. A decoder recovers the RGB appearance and the local 3D shape around $p_i$ from $z^{c}_i$, and the 3D displacement to the next time step from $z^{m}_i$. To make the content independent of position, we train $z^{c}_i$ to stay the same when a surface point moves. Moving an object thus changes mainly the position and motion of its tokens, not their content.

\paragraph{4D WAM.}
This separation simplifies prediction, because most of the near future is the current scene with some objects moved. 
Given the current tokens $z_t$, the instruction, and proprioception, the 4D WAM first generates an action chunk $\hat a_{t:t+H}$ and then predicts how each token responds to it.

The action chunk comes from an action transformer $u_\theta$ that alternates cross-attention and self-attention. A frozen vision-language model encodes the instruction and the RGB frames, and the cross-attention layers read its tokens. To inform the action of the scene geometry, we pool the 4D tokens into a context vector $c_t$, in which tokens closer to a gripper receive larger weights, and combine it with proprioception. This context is added to the action tokens inside the transformer and is also given to the action head. We train $u_\theta$ with rectified flow~\citep{rectifiedflow} to turn Gaussian noise $a^0$ into the demonstrated chunk $a^1$:
\begin{equation}
  \mathcal{L}_{\mathrm{WAM}} = \mathbb{E}_{a^0,a^1,\tau}
  \bigl\| u_\theta(a^\tau, \tau \mid o_t, \ell, c_t) - (a^1 - a^0) \bigr\|^2,
  \label{eq:flow}
\end{equation}
where $a^\tau=(1-\tau)a^0+\tau a^1$ and $\tau\in[0,1]$.

A 4D point response head then predicts the outcome of the chunk.
The motion latent $z^{m}_i$ describes the current motion and serves only as input.
Future motion is predicted directly in 3D, as the displacement $\Delta_{i,h}$ from the current position $p_i$ at time steps $h$ within the chunk.
Most motion in a manipulation scene is caused by the arms, so the head starts from their motion. Forward kinematics gives the gripper poses along the chunk, and $d^{k}_{i,h}$ denotes the displacement that token $i$ would undergo if it moved rigidly with gripper $k$. From the encoded token and these proposals, a small MLP predicts mixture weights over staying static ($w^{0}_{i,h}$) and moving with a gripper ($w^{k}_{i,h}$), together with a residual $\rho_{i,h}$ for motion that neither proposal explains:
\begin{equation}
  \hat p_{i,t+h} = p_i + \Delta_{i,h},
  \qquad
  \Delta_{i,h} = \sum_{k\geq 1} w^{k}_{i,h}\, d^{k}_{i,h} + \bigl(1-w^{0}_{i,h}\bigr)\,\rho_{i,h} .
  \label{eq:transport}
\end{equation}
The content latent $z^{c}_i$ travels with its token unchanged. The head is trained by regression on the true displacement of each token. We obtain this target from the poses that the simulator records for the demonstrations: each token is assigned to the rigid body it lies on and follows that body to its future pose. The head stays lightweight because it reuses the frozen 4D GAE encoder and predicts tokens rather than pixels.

\begin{figure*}[t]
  \centering
  \includegraphics[width=\textwidth]{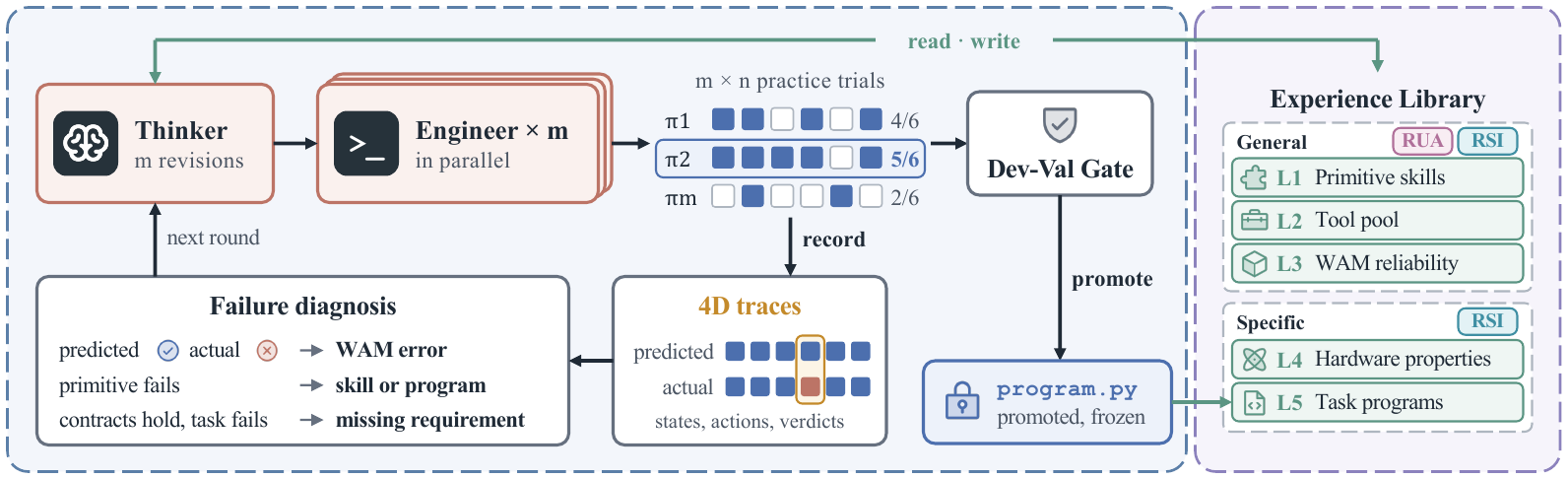}
  \caption{\textbf{Recursive self-improvement in E5prit-RSI.} In each round, a Thinker proposes $m$ revisions and Engineers implement them as candidate programs, which are tested on $n$ practice layouts with the loop in \cref{fig:framework}. The recorded 4D traces show where the predicted and the actual verdicts differ, and the resulting diagnosis guides the next round. The strongest candidate is promoted only if it passes the Dev-Val gate, and is then stored in the experience library. E5prit-RUA reads only the general layers (L1 to L3), whereas E5prit-RSI evolves all five. Trial results are schematic.}
  \label{fig:rsi}
\end{figure*}

\paragraph{From prediction to verdict.}
The 4D WAM serves as the \emph{Predictor} of E5prit. The predicted token positions move the objects in $S_t$ and yield the predicted states $\hat S_{t+1:t+H}$. 
The predicted outcome before execution and the actual outcome afterward are thus both sequences of 4D states, and the Critic checks them against the same contract:
\begin{equation}
  \hat v_t = v\bigl(C;\hat S_{t+1:t+H}\bigr),
  \qquad
  v_t = v\bigl(C;S_{t+1:t+H}\bigr).
  \label{eq:verdicts}
\end{equation}
Here, $\hat v_t$ tells whether the action is expected to succeed, and $v_t$ whether it did. If the laptop is predicted to slide off the stand, the action is rejected before it is executed. If it slides off after execution despite a favorable prediction, $v_t$ reveals both the failed placement and the wrong prediction.

\subsection{E5prit Stages: From Explore to Evolve}
\label{sec:five}

The two verdicts turn prediction and measurement into decisions. Within an episode, the predicted verdict decides how to act, and the actual verdict decides when to think. Across episodes, comparing the two reveals what to learn. The five stages follow these decisions: \emph{explore}, \emph{envision}, and \emph{execute} serve the first, \emph{evaluate} the second, and \emph{evolve} the third.

\paragraph{How to act: explore, envision, and execute.}
At each step, the program first explores the scene to update $S_t$, moving a wrist camera when an object in the contract is occluded. 
It then queries the Predictor, which jointly generates an action chunk $\hat a_{t:t+H}$ and the resulting world transition $\hat S_{t+1:t+H}$, and the Critic checks this transition against the contract to obtain $\hat v_t$. 
A favorable verdict alone, however, does not justify execution, because the prediction itself may be wrong. 
The program therefore weighs the WAM against a motion primitive computed from the measured state, according to how often each has satisfied the same types of relations in the past. It executes the generated chunk only if
\begin{equation}
  \hat v_t = \text{holds}
  \quad\text{and}\quad
  q_{\mathrm{wam}}(C) \ge q_{\mathrm{prim}}(C),
  \label{eq:source}
\end{equation}
where $q_{\mathrm{wam}}(C)$ and $q_{\mathrm{prim}}(C)$ are the lowest past success rates of the two sources over the relations in $C$. Otherwise, it executes the primitive after checking reachability and collisions.

\begin{algorithm}[tb]
  \caption{One episode (E5prit-RUA and E5prit-RSI)}
  \label{alg:episode}
  \begin{algorithmic}[1]
    \STATE \textbf{function} \textsc{RunEpisode}$(\pi, \mathcal{L})$
    \FOR{each step of $\pi$ with contract $C$}
      \STATE update the 4D state $S_t$ \hfill \emph{explore}
      \STATE $\hat a, \hat S \leftarrow \mathrm{WAM}(o_t,\ell)$;\; $\hat v_t \leftarrow v(C;\hat S)$ \hfill \emph{envision}
      \STATE run $\hat a$ if \cref{eq:source} holds, else a primitive \hfill \emph{execute}
      \STATE $v_t \leftarrow v(C;S)$ \hfill \emph{evaluate}
      \WHILE{$v_t \neq$ holds and budget remains}
        \STATE recover with $\pi$ if $g_t=0$, else with $M$
        \STATE update $S_t$ and $v_t$
      \ENDWHILE
    \ENDFOR
    \STATE \textbf{return} task score and 4D trace
  \end{algorithmic}
\end{algorithm}

\paragraph{When to think: evaluate.}
Since execution may still deviate from the prediction, the Critic evaluates the actual outcome against the same contract and returns $v_t$. If the contract holds, the program proceeds without any reasoning. Otherwise, it first resorts to its own recoveries, such as regrasping after a slip, and calls the LLM only when these are exhausted:
\begin{equation}
  g_t = \mathbf{1}\bigl[\,v_t \neq \text{holds} \,\text{ and }\, \pi \text{ has no recovery left}\,\bigr].
  \label{eq:gate}
\end{equation}
The LLM then acts as a \emph{Repairer}. Given the unmet relation, the 4D state, and recent images, it supplies missing information or writes a short program that repairs the step under the same contract. The cost of reasoning thus scales with the number of surprises in an episode rather than its length. \cref{alg:episode} summarizes the loop.

\begin{algorithm}[tb]
  \caption{Evolution across episodes (E5prit-RSI only)}
  \label{alg:evolve}
  \begin{algorithmic}[1]
    \STATE \textbf{function} \textsc{Evolve}$(\pi, \mathcal{L})$
    \STATE $\mathcal{E} \leftarrow$ 4D traces of $\pi$ on practice layouts
    \REPEAT
      \STATE Thinker: diagnose $\mathcal{E}$ and propose $m$ revisions
      \STATE Engineers: write candidates $\pi^1,\dots,\pi^m$
      \STATE \textsc{RunEpisode} for each $\pi^j$ on $n$ practice layouts, and add the traces to $\mathcal{E}$
      \STATE $\pi \leftarrow \pi^{j}$ if the best candidate $\pi^j$ passes the gate
      \STATE Thinker: record the lessons of the round
    \UNTIL{$\pi$ reaches the target or the budget is spent}
    \STATE Thinker: distill the lessons into $\mathcal{L}$
    \STATE \textbf{return} $\pi, \mathcal{L}$ \hfill frozen
  \end{algorithmic}
\end{algorithm}

\paragraph{What to learn: evolve.}
A repair benefits only the current episode. The evolve stage turns it into lasting experience by refining the program and the library over successive rounds, each building on the last (\cref{fig:rsi}). It learns from \emph{4D traces}, which record the states, actions, and verdicts of practice episodes. Comparing the two verdicts in a trace reveals not only that a step failed but also why. A violation after a favorable prediction exposes an error of the WAM, a failed primitive points to the skill or the program that called it, and a failed task whose contracts all held indicates a missing requirement.

Guided by this diagnosis, a \emph{Thinker} proposes $m$ revisions, which \emph{Engineers} implement as candidate programs and test in parallel on $n$ practice layouts. The strongest candidate must then pass the \emph{Dev-Val gate}, a comparison with the current program on separate validation layouts. Contracts guide the individual steps, whereas the gate counts task success under the fixed criteria of the benchmark. Let $n^{+}$ and $n^{-}$ be the numbers of layouts solved only by the candidate and only by the current program. The candidate is promoted if
\begin{equation}
  n^{+} > n^{-} \quad\text{and}\quad n^{-} \le \delta ,
  \label{eq:promote}
\end{equation}
that is, if it brings a net gain while losing at most $\delta$ of the layouts already solved. \cref{alg:evolve} summarizes the procedure.

\begin{table}[t]
\centering
\small
\caption{\textbf{The experience library.} The last column shows when E5prit-RSI revises each layer. E5prit-RUA only reads the general layers.}
\label{tab:library}
\setlength{\tabcolsep}{3pt}
\begin{tabular*}{\columnwidth}{@{\hspace{\tabcolsep}\extracolsep{\fill}}l >{\raggedright\arraybackslash}p{0.21\columnwidth} >{\raggedright\arraybackslash}p{0.34\columnwidth} >{\raggedright\arraybackslash}p{0.29\columnwidth}}
\toprule
 & \textbf{Layer} & \textbf{Example} & \textbf{Revised when} \\
\midrule
\TableGroup{4}{General: E5prit-RUA and E5prit-RSI}
L1 & Primitive skills & Release an object only once it is supported & A repair applies beyond one task \\
L2 & Tool pool & Triangulation, inverse kinematics & An object cannot be located or reached \\
L3 & WAM reliability & Reliable for folding cloth but not for sweeping blocks & Predicted and actual verdicts differ \\
\midrule
\TableGroup{4}{Specific: E5prit-RSI only}
L4 & Hardware properties & Gripper limits measured on the platform & An error recurs across tasks \\
L5 & Task programs & The promoted program of each task & A candidate passes the gate \\
\bottomrule
\end{tabular*}
\end{table}

\paragraph{What to keep: the experience library.}
The lessons of each round are stored in the library $\mathcal{L}$, whose five layers are ordered by how widely they transfer (\cref{tab:library}). The general layers contain primitive skills (L1), tools for perception and planning (L2), and the reliability of the WAM (L3), which provides $q_{\mathrm{wam}}$ in \cref{eq:source}. The specific layers contain hardware properties (L4) and the promoted program of each task (L5). This separation allows experience to transfer to new tasks without the details of a particular robot or task.

\subsection{Development and Deployment}
\label{sec:develop}

Every program is first developed and then deployed. In \emph{development}, LLM agents write the program and may refine it through practice. In \emph{deployment}, the finished program controls the robot and calls the LLM only when \cref{eq:gate} requires it. E5prit-RUA and E5prit-RSI share the same preparation and the same deployment loop, and differ only in how their programs are developed.

\paragraph{Preparation.}
Before turning to our target benchmark, RoboDojo~\citep{robodojo}, we prepare the 4D models and the general layers of the library. We train the 4D GAE on demonstrations from RoboTwin~2.0~\citep{robotwin2}, VLABench~\citep{vlabench}, LIBERO-Plus~\citep{liberoplus}, and the official public demonstrations of RoboDojo. We then train the 4D WAM on the same data to predict actions together with the future tokens. Metric 3D positions give these sources a common representation, so only the layers for robot states and actions are specific to each robot. With both models frozen, we cold-start the library by running the five stages on the three simulation benchmarks, beginning with a few basic primitives and tools. Of the resulting library, only L1 to L3 carry over to RoboDojo.

\paragraph{Development.}
E5prit-RUA develops its program without practice, within the same episode in which the program is deployed. At the start of the episode, a Thinker plans the steps and their contracts, and an Engineer implements them using L1 to L3. The program is then deployed immediately, and nothing is carried over to the next episode.

E5prit-RSI completes development before deployment, through practice on RoboDojo. It is warm-started with L1 to L3 and the programs that E5prit-RUA wrote on the practice layouts, and refines them through repeated rounds of the evolve stage. Practice episodes run the same loop as deployment, so their 4D traces expose the failures that a deployed program would face. Later tasks inherit L1 to L4 from earlier ones, which lets experience accumulate across tasks as well as episodes. Once a program reaches its target or exhausts its budget, it is frozen in L5.

\paragraph{Deployment.}
At test time, E5prit-RUA runs the program it has just written, whereas E5prit-RSI retrieves its frozen program from L5. From this point on, the two are identical: the program explores, envisions, executes, and evaluates, and a Repairer steps in only when the program cannot recover. A repair serves the current episode alone. It changes neither the stored programs nor the library, so test episodes remain independent of one another.

\begin{table*}[t]
\centering
\footnotesize
\caption{\textbf{Results on RoboDojo.} Success rate (SR) and score are reported in percent, grouped by evaluation setting, with the best result in each group in bold. Public entries are taken from the official leaderboard, where an asterisk marks agents outside the standard agent-track rules.}
\label{tab:main}
\setlength{\tabcolsep}{3.2pt}
\begin{tabular*}{\textwidth}{@{\hspace{\tabcolsep}\extracolsep{\fill}}lcccccccccc}
\toprule
\multirow{2}{*}[-3pt]{\textbf{Method}} & \multicolumn{2}{c}{\textbf{Generalization}} & \multicolumn{2}{c}{\textbf{Long-horizon}} & \multicolumn{2}{c}{\textbf{Precision}} & \multicolumn{2}{c}{\textbf{Memory}} & \multicolumn{2}{c}{\textbf{Average}} \\
\cmidrule(lr){2-3}\cmidrule(lr){4-5}\cmidrule(lr){6-7}\cmidrule(lr){8-9}\cmidrule(lr){10-11}
& SR & Score & SR & Score & SR & Score & SR & Score & SR & Score \\
\midrule
\TableGroup{11}{Learned policies (VLAs and WAMs)}
Fast-WAM~\citep{fastwam} & 1.11 & 2.34 & 5.17 & 9.14 & 0.00 & 1.96 & 3.44 & 3.55 & 2.43 & 4.25 \\
X-WAM~\citep{xwam} & 3.33 & 7.39 & 9.08 & 17.47 & 1.83 & 6.72 & 4.67 & 6.32 & 4.73 & 9.48 \\
$\pi_{0.5}$~\citep{pi05} & 8.17 & 13.38 & 14.67 & 23.54 & 5.50 & 12.40 & 4.67 & 5.89 & 8.25 & 13.80 \\
OpenWAM-$\alpha$~\citep{openwam} & 14.84 & 20.71 & 25.33 & 34.93 & 9.25 & 18.45 & 9.11 & 10.41 & 14.63 & 21.13 \\
GalaxeaVLA (G0.5)~\citep{galaxeag05} & 12.83 & 18.46 & \textbf{32.25} & \textbf{44.12} & \textbf{20.42} & 28.25 & 7.33 & 8.61 & 18.21 & 24.86 \\
\OursRow{11}
\textbf{4D WAM (ours)} & \textbf{20.00} & \textbf{25.21} & 22.50 & 35.19 & 18.75 & \textbf{28.44} & \textbf{56.67} & \textbf{56.83} & \textbf{29.48} & \textbf{36.42} \\
\midrule
\TableGroup{11}{Robot-use agents under standard agent-track rules}
GPT-6 Astra (official baseline)~\citep{unexpectedrobotpolicy} & 30.50 & 33.36 & 8.25 & 21.45 & 4.00 & 12.65 & 38.67 & 43.04 & 20.36 & 27.63 \\
ActBridge v1.0~\citep{actbridge} & 25.00 & 31.54 & 10.75 & 41.20 & 14.75 & 28.22 & 66.33 & 72.95 & 29.21 & 43.48 \\
Riemann-RUA~\citep{riemannrua} & 40.67 & 47.62 & 44.50 & 63.97 & 67.50 & 71.60 & 64.67 & 65.43 & 54.34 & 62.16 \\
SOLVE-Base~\citep{solve} & 63.67 & 68.86 & 62.75 & 72.58 & 59.00 & 64.67 & 92.67 & 93.00 & 69.52 & 74.78 \\
KnowinAgent-Uni Lite~\citep{knowinagent} & 79.33 & 81.84 & 83.75 & 86.76 & 81.00 & 82.01 & 90.67 & 91.17 & 83.69 & 85.45 \\
HERON-WorldRUA~\citep{heronworldrua} & 73.50 & 77.05 & 80.50 & 87.20 & 79.25 & 81.23 & 98.00 & 98.00 & 82.81 & 85.87 \\
\OursRow{11}
\textbf{E5prit-RUA (ours)} & \textbf{96.67} & \textbf{97.71} & \textbf{93.75} & \textbf{95.88} & \textbf{97.50} & \textbf{97.50} & \textbf{100.00} & \textbf{100.00} & \textbf{96.98} & \textbf{97.77} \\
\midrule
\TableGroup{11}{Robot-use agents outside standard rules, e.g., with benchmark practice}
BennuFork*~\citep{bennufork} & 65.00 & 70.77 & 56.50 & 73.41 & 89.00 & 90.62 & 83.00 & 85.55 & 73.38 & 80.09 \\
PyRUA-REAL*~\citep{pyruareal} & 55.33 & 60.65 & 73.00 & 84.62 & 92.00 & 93.04 & 86.67 & 87.35 & 76.75 & 81.42 \\
Mibot-RUA*~\citep{mibotrua} & 69.84 & 75.07 & 77.00 & 87.09 & 73.50 & 76.39 & 97.00 & 97.23 & 79.33 & 83.95 \\
HyperBrain-RSI*~\citep{hyperbrainrsi} & 79.50 & 84.83 & 82.75 & 90.56 & 84.25 & 85.24 & 98.00 & 98.17 & 86.13 & 89.70 \\
HexaShell*~\citep{hexashell} & 80.00 & 83.72 & 86.75 & 89.71 & 84.00 & 86.44 & \textbf{99.33} & \textbf{99.33} & 87.52 & 89.80 \\
\OursRow{11}
\textbf{E5prit-RSI* (ours)} & \textbf{87.33} & \textbf{89.26} & \textbf{90.26} & \textbf{95.49} & \textbf{98.75} & \textbf{99.03} & 95.00 & 95.32 & \textbf{92.83} & \textbf{94.78} \\
\bottomrule
\end{tabular*}
\end{table*}

\section{Experiments}
\label{sec:experiments}

We evaluate E5prit on RoboDojo~\citep{robodojo} to test both online reasoning without practice and recursive self-improvement across episodes. We first describe the setup (\cref{sec:exp-setup}) and compare our 4D WAM, E5prit-RUA, and E5prit-RSI with public baselines (\cref{sec:exp-main}). We then analyze evolution gains and efficiency (\cref{sec:exp-evolve}) and ablate each component (\cref{sec:exp-ablation}).

\subsection{Setup}
\label{sec:exp-setup}

\paragraph{Benchmark.}
RoboDojo~\citep{robodojo} tests bimanual manipulation across four dimensions covering generalization, long-horizon execution, precision, and memory. We run all 34 tasks of its agent track. Following the official leaderboard, we average tasks within each dimension and take the macro-average across all four dimensions. We report both success rate (SR) and score, where score also credits partial progress.

\paragraph{Protocol.}
We evaluate our methods locally using the official RoboDojo tasks, simulator, and metrics. E5prit-RUA attempts every task without practicing on RoboDojo and carries nothing over across episodes. Each episode begins from the general layers L1 to L3 of the experience library, initialized on RoboTwin~2.0, VLABench, and LIBERO-Plus (\cref{sec:develop}). E5prit-RSI instead evolves on the practice and validation layouts of RoboDojo before freezing its task programs in L5. Each task is evaluated on at least 10 test layouts.

\paragraph{Implementation.}
The 4D GAE and 4D WAM follow the training protocol in \cref{sec:develop} and remain frozen throughout evaluation. All LLM roles in both agents use GPT-6.3 Astra~\citep{gpt63astra}.
E5prit-RSI is started from L1 to L3 and the initial programs generated by E5prit-RUA, and its Engineers may consult public agent implementations.

\subsection{Performance}
\label{sec:exp-main}

\begin{figure*}[t]
  \centering
  \includegraphics[width=\textwidth]{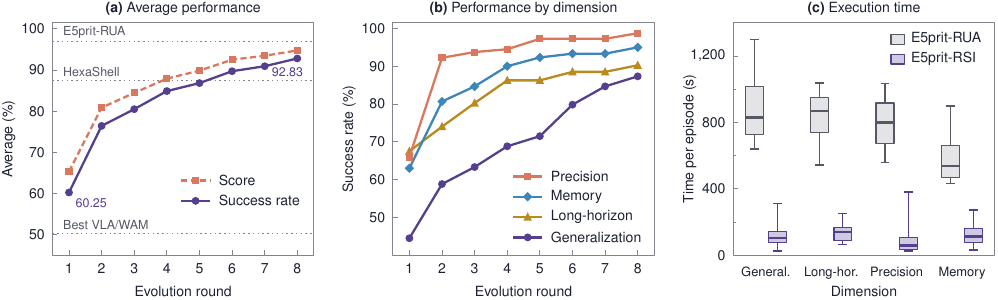}
  \caption{\textbf{Gains and efficiency of recursive self-improvement.} (a) Average success rate and score of E5prit-RSI across evolution rounds. Dotted lines mark the success rates of E5prit-RUA, HexaShell, and the top learned policy on the full leaderboard. (b) Success rate by dimension. Tasks with more than eight rounds are resampled to eight points, ending at the final frozen program. (c) Execution time per episode on the test layouts. Boxes show the median and quartiles across tasks, and whiskers show the full range.}
  \label{fig:results}
\end{figure*}

\begin{table}[t]
\centering 
\small
\caption{\textbf{Runtime and LLM cost of E5prit-RUA versus E5prit-RSI.} The top block covers the test layouts. The bottom block averages over the tasks where E5prit-RSI still calls the Repairer, counting only its episodes with a call.}
\label{tab:cost}
\setlength{\tabcolsep}{4.5pt}
\begin{tabular*}{\columnwidth}{@{\hspace{\tabcolsep}\extracolsep{\fill}}lcc}
\toprule
 & \textbf{E5prit-RUA} & \textbf{E5prit-RSI} \\
\midrule
Mean time (s)                 & 800 & \textbf{120} \\
Median time (s)               & 754 & \textbf{89} \\
Episodes with LLM calls (\%)  & 100 & \textbf{1.8} \\
\midrule
LLM calls per episode         & 43.3 & \textbf{1.2} \\
Tokens per episode            & 2,240K & \textbf{38.2K} \\
\bottomrule
\end{tabular*}
\end{table}

\begin{table*}[t]
\centering
\footnotesize
\caption{\textbf{Ablation on six contact-rich tasks.} We report task scores as components are added cumulatively to a single-shot GPT-6.3 Astra program. The final row also reflects concurrent program refinements from the last evolution round.}
\label{tab:ablation}
\setlength{\tabcolsep}{3.2pt}
\renewcommand{\arraystretch}{1.15}
\begin{tabular*}{\textwidth}{@{\hspace{\tabcolsep}\extracolsep{\fill}}lccccccc}
\toprule
\textbf{Variant} & Insert key & Make toast & Deposit coin & Fill pen holder & Hang mugs & Fold clothes & \textbf{Average} \\
\midrule
4D WAM alone & 13.5 & 10.0 & 6.0 & 34.5 & 6.5 & 47.0 & 19.6 \\
\midrule
GPT-6.3 Astra program & 12.5 & 4.2 & 20.0 & 8.3 & 11.7 & 16.7 & 12.2 \\
\quad + experience library & 60.9 & 20.0 & 78.8 & 33.8 & 76.1 & 55.6 & 54.2 \\
\quad + rule-based 4D state & 84.7 & 62.0 & 79.2 & 83.8 & 85.6 & 73.2 & 78.1 \\
\quad + 4D WAM (\textbf{E5prit-RSI}) & \textbf{98.3} & \textbf{83.5} & \textbf{98.4} & \textbf{91.4} & \textbf{91.6} & \textbf{93.6} & \textbf{92.8} \\
\bottomrule
\end{tabular*}
\end{table*}

\paragraph{Standalone 4D WAM.}
As a standalone policy, our 4D WAM reaches a score of 36.42 and outperforms all public learned policies in \cref{tab:main}. Its performance varies sharply across tasks. It leads learned baselines by a wide margin on memory, trails GalaxeaVLA on long-horizon tasks, and ranges from zero to full success on individual tasks (\cref{tab:tasks}). E5prit therefore pairs the 4D WAM with geometric motion primitives instead of relying on learned actions alone.

\paragraph{E5prit-RUA.}
E5prit-RUA reaches a score of 97.77, nearly twelve points ahead of the previous best method without practice, HERON-WorldRUA, and leads on every dimension. The margin is largest on generalization and smallest on memory, where HERON-WorldRUA is also strong. Even without benchmark practice, E5prit-RUA achieves high reliability by synthesizing programs from L1 to L3, checking the contract of each step before and after execution, and calling the Repairer only when needed.

\paragraph{E5prit-RSI.}
E5prit-RSI reaches a score of 94.78, setting a new state of the art among agents that practice on RoboDojo. It surpasses HexaShell on generalization, long-horizon execution, and precision, with the largest gain in precision where iterative refinement resolves tight contact tolerances. HexaShell remains ahead only on memory. Notably, E5prit-RSI stays within three points of E5prit-RUA while calling the LLM in fewer than 2\% of its test episodes (\cref{tab:cost}). Most online reasoning is thus distilled into frozen programs.

\subsection{Evolution Gains and Efficiency}
\label{sec:exp-evolve}

\paragraph{Evolution dynamics.}
Across eight rounds, evolution raises the average success rate of E5prit-RSI from 60.25\% to 92.83\% (\cref{fig:results}a). Despite starting from E5prit-RUA programs, the first round still trails E5prit-RUA. A single frozen program must handle every layout of a task, whereas E5prit-RUA writes and repairs a custom program for each episode. Later rounds close most of this gap at different rates across dimensions (\cref{fig:results}b). Precision converges mostly in one round, whereas generalization starts lowest and rises through the final round.

\paragraph{Runtime efficiency.}

Compiling reasoning into frozen programs yields substantial savings at deployment: on the test layouts in \cref{tab:cost}, E5prit-RSI runs more than six times faster than E5prit-RUA, and across all tasks in \cref{fig:results}c, the slowest evolved program still finishes faster than the fastest online run. Even when the Repairer is triggered, the cost remains far lower: on tasks where E5prit-RSI still calls the Repairer and counting only episodes with a call, per-episode LLM calls drop from 43.3 to 1.2 and per-episode token usage from 2,240K to 38.2K. These deployment savings come at an upfront cost, however: evolution requires a large token budget, roughly comparable to running E5prit-RUA online for many episodes on each task, so practice pays off for frequently repeated tasks. The two variants also exhibit complementary strengths (\cref{tab:tasks}): E5prit-RUA better handles unexpected scene variation, such as sweeping blocks and organizing a table, whereas E5prit-RSI leads on the few tasks where the programs written online by E5prit-RUA still fail, such as playing the xylophone and filling the egg holder. Accordingly, online synthesis is better suited to novel tasks, while self-evolution is better suited to recurring ones.

\subsection{Ablation Study}
\label{sec:exp-ablation}

\cref{tab:ablation} isolates the contribution of each component on six contact-rich tasks. A GPT-6.3 Astra program generated in a single shot without library support or 4D feedback scores below the standalone 4D WAM. Adding the experience library produces the largest single jump by supplying reusable primitives, perception tools, and task structure. Adding the rule-based 4D state (\cref{sec:prelim}) brings a second major gain, especially on making toast and filling a pen holder, where generic skills alone fall short. Integrating the 4D WAM completes E5prit-RSI and achieves the highest score on every task, raising the average from 78.1 to 92.8. The final integration improves all six tasks, with especially large gains on making toast, folding clothes, and depositing a coin. In folding clothes, the WAM replaces almost the entire scripted routine and still improves the score. Scripted geometry and learned visuomotor control act as genuine complements. Overall, every component contributes: the experience library and the rule-based 4D state account for most of the gain, and the 4D WAM further improves contact-rich and deformable tasks.

\section{Conclusion}
\label{sec:conclusion}

In this paper, we presented E5prit, a robot-use agent framework that brings physical foresight and verification into a shared 4D representation.
At its core, the 4D contract applies the same physical criteria to the predicted outcome of an action before execution and to its actual outcome afterward, and the LLM is called only when the program cannot resolve a violation.
Through recursive self-improvement, E5prit further turns the experience gained from these violations into validated programs and reusable skills.
On RoboDojo, E5prit achieves state-of-the-art results both with and without self-improvement.
Self-improvement also greatly reduces the number of LLM calls while maintaining a comparable score.

These results suggest that robot-use agents need not trade reliability for efficiency.
Once reasoning is stored in programs that can be executed, checked, and revised, routine execution no longer depends on an LLM, and experience from one episode can benefit the next.
Our evaluation is currently limited to simulation, and scenes in which many objects move at once, such as sweeping blocks, remain challenging for the evolved programs.
In future work, we will improve the accuracy of 4D prediction, extend contracts to such multi-object interactions, and deploy E5prit on real robots.
We hope that this work encourages further research on robot agents that combine physical foresight with continual self-improvement.

\section*{Impact Statement}
This paper presents work whose goal is to advance the field of machine learning. There are many potential societal consequences of our work, none of which we feel must be specifically highlighted here.

\section*{AI Disclosure Statement}
LLMs are a component of the proposed method, as described in \cref{sec:method}. We also used LLM-based tools to assist with coding and data analysis. The authors reviewed all AI-assisted content and take full responsibility for the paper.

\clearpage
\appendix
\hypersetup{pageanchor=false}
\setcounter{page}{1}
\makeatletter
\@for\SuppCounter:=figure,table,equation,algorithm,tcb@cnt@excerpt\do{%
  \setcounter{\SuppCounter}{0}%
  \expandafter\edef\csname the\SuppCounter\endcsname{A\noexpand\arabic{\SuppCounter}}%
  \expandafter\edef\csname theH\SuppCounter\endcsname{supp.\noexpand\arabic{\SuppCounter}}}
\makeatother
\MakeSupplementTitle

\section{Further Details and Results}
\label{sec:supp}

\begin{figure*}[t]
  \centering
  \includegraphics[width=\textwidth]{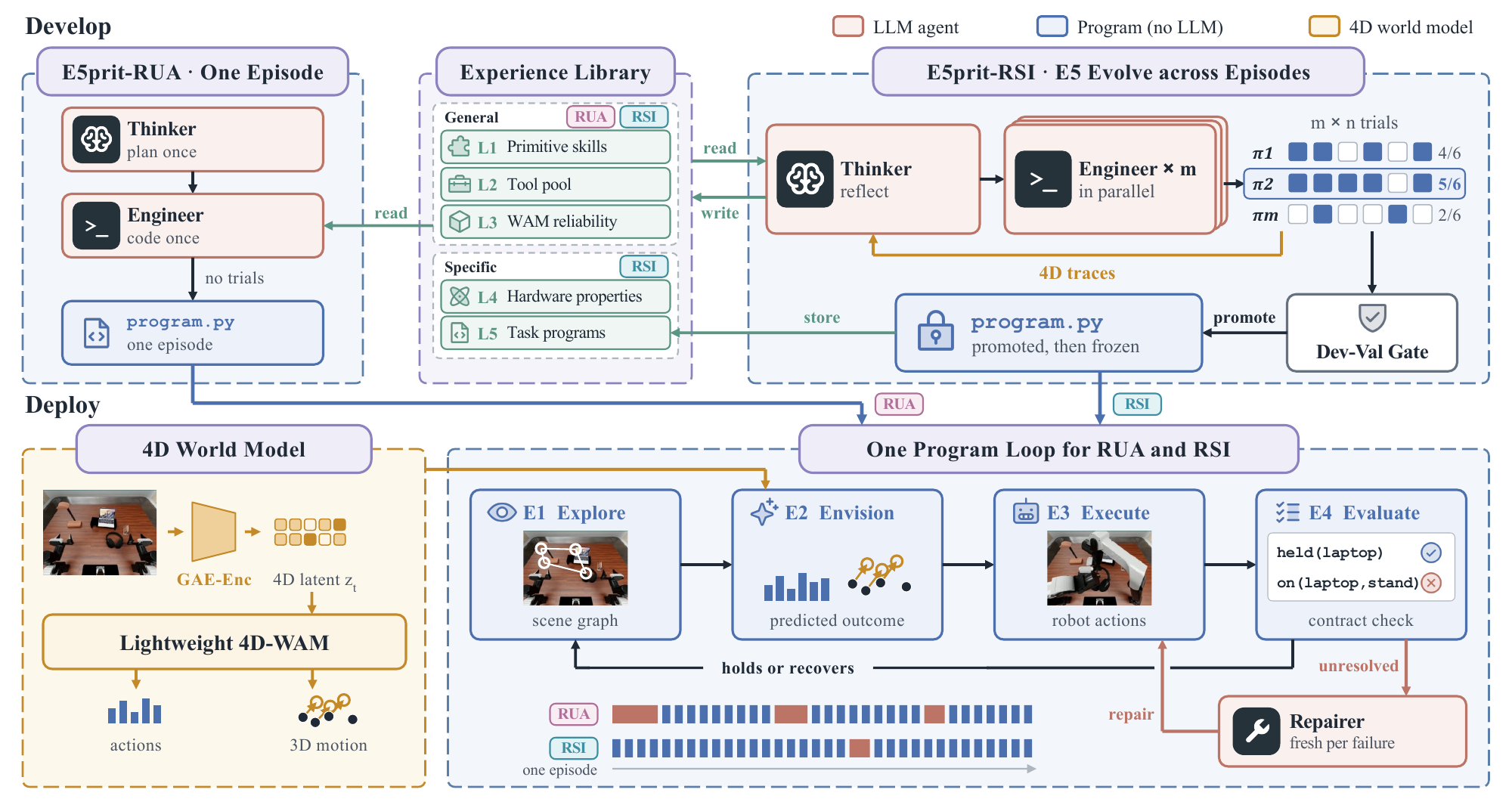}
  \caption{\textbf{Complete view of E5prit.} This figure combines \cref{fig:framework,fig:rsi} and adds an overview of the 4D world model. Colors show who acts: LLM agents (red), programs that run without an LLM (blue), and the 4D world model (gold). \emph{Top:} a Thinker and Engineers develop programs. E5prit-RUA reads only the general layers of the experience library (L1 to L3) and writes one program within the episode, without trial rollouts. E5prit-RSI starts from the same layers, tests candidate programs in trial rollouts over many rounds, and evolves all five layers. \emph{Bottom:} both variants deploy their programs in the same loop, which explores the scene, envisions the outcome of a proposed action, executes an action, and evaluates its 4D contract on the actual outcome. The loop continues when the contract holds or the program recovers. The trial rollouts of E5prit-RSI run this loop as well. Each failure that the program cannot resolve calls a fresh Repairer. Rollout results and timelines are schematic.}
  \label{fig:supp-framework}
\end{figure*}

This supplement provides a complete view of the framework (\cref{fig:supp-framework}), the instructions and code excerpts of E5prit-RUA (\cref{sec:supp-prompts}), and the results for each task (\cref{tab:tasks}).

\subsection{Complete View of E5prit}
\label{sec:supp-overview}

E5prit operates on two time scales, and \cref{fig:supp-framework} shows both in a single view. Within an episode, a program acts and recovers from failures. Across episodes, the program itself improves.

Both variants run the loop of \cref{alg:episode}, and \cref{alg:evolve} places it inside a second loop that only E5prit-RSI runs. Each practice episode returns a score and a 4D trace, which show whether a program failed and where. The Thinker turns this evidence into $m$ revisions, the Engineers implement them, and the best candidate replaces the current program only if it passes the Dev-Val gate.

\subsection{Instructions and Code of E5prit-RUA}
\label{sec:supp-prompts}

We quote the main instructions of E5prit-RUA and four excerpts from its released code, with omissions marked by [...].

\paragraph{Instructions.}
\cref{box:rua} covers the whole episode. The agent grounds every motion in live measurements, keeps track of objects over time, checks its own actions in closed loop, and confirms the result before it finishes.

\begin{excerpt}{Instructions of E5prit-RUA}{box:rua}
\begin{lstlisting}[style=prompt]
## Session Policy & Tooling Mode
2. Grounded control: Derive every pose, direction vector, and arm choice from live calibrated sensors rather than guessing from clip footage.
[...]
4. Hybrid execution: Run calibrated math, reachability checks, and integrated closed-loop Python inside `run_code` (read `read_ops_guide('reference')` once for signatures; `'contract'`, `'workflows'`, and `'recovery'` are also readable). [...]
5. Completion check: Prior to calling `complete_episode(status="completed", report=...)`, wait via `wait(steps=5)` for physics to settle, verify via `verify_goal_visual()`, and confirm every required condition using live frames and arm readouts.

### world4D - Object Identity and Temporal Memory
When you need to recognize an object across steps, call `bind_object(entity_id, det_record)` with a `find_object_3d` or `measure_object_multiview` result or one instance from `detect_all_3d`. Use current views and action history to decide whether to reuse an ID. Detection indices can change. If unsure, skip binding. Use `object_history(entity_id)` to compare earlier measurements with current observations. Past positions may be stale.

### Closed-Loop Execution
Author concise, self-verifying `run_code` snippets that combine sensing, clearance checks, action, and receipt inspection instead of burning turns on single queries. [...] Verify grip security before carrying: `holding == 'yes'` indicates jaw resistance rather than task success. [...]

\end{lstlisting}
\end{excerpt}

\paragraph{The 4D state.}
\cref{box:state} shows how the released code of E5prit-RUA keeps objects in the 4D state. Each measurement of an object is bound to a persistent identity and stored with its time step, 3D center, size, and orientation. The history of an object is kept in temporal order, so the program can follow it over time and across views.

\begin{excerpt}{Binding an object to the 4D state}{box:state}
\begin{lstlisting}[style=python]
class World4D:
    """In-memory World4D registry of obstacle boxes
    and explicit object state history."""
    [...]
    def bind_object(self, object_id, observation):
        """Append one explicitly bound object observation
        without altering obstacle boxes."""
        clean_id = str(object_id).strip()
        [...]
        pose = observation.get("object_pose")
        [...]
        center = finite_vector(pose.get("center_xyz"), 3,
                               "object_pose.center_xyz")
        length_m = _require_finite_scalar(pose, "length_m")
        width_m = _require_finite_scalar(pose, "width_m")
        height_m = _require_finite_scalar(pose, "height_m")
        long_axis_deg = _require_finite_scalar(
            pose, "long_axis_deg")
        [...]
        record = {
            "object_id": clean_id,
            "tick": tick_val,
            [...]
            "center_xyz": _rounded_coords(center, 4),
            "length_m": round(length_m, 4),
            "width_m": round(width_m, 4),
            "height_m": round(height_m, 4),
            "long_axis_deg": round(long_axis_deg, 2),
        }
        bucket = list(self._history.get(clean_id, ()))
        new_key = _snapshot_dedup_key(record)
        if not any(_snapshot_dedup_key(item) == new_key
                   for item in bucket):
            insert_at = len(bucket)
            for idx, existing in enumerate(bucket):
                if int(existing["tick"]) > tick_val:
                    insert_at = idx
                    break
            bucket.insert(insert_at, record)
            if len(bucket) > self._MAX_HISTORY_PER_ID:
                bucket = bucket[-self._MAX_HISTORY_PER_ID:]
            self._history[clean_id] = bucket
        return {"object_id": clean_id, "tick": tick_val,
                "count": len(bucket)}
\end{lstlisting}
\end{excerpt}

\paragraph{Screening the actions of the 4D WAM.}
\cref{box:guard} shows how the released code screens every action generated by the 4D WAM before it reaches the robot. An action is rejected if it leaves the joint limits, jumps too far from the measured joint state, or opens a gripper that should stay closed. The motion is then interpolated and tested for collisions between the arms, with the table, and with the obstacles recorded in the 4D state. A rejected action is never executed, and the reason is returned to the program.

\begin{excerpt}{Screening an action generated by the 4D WAM}{box:guard}
\begin{lstlisting}[style=python]
def _screen_action(self, raw_item, live_obs, live_q14, *,
                   active_arms, hold_joints,
                   opening_limits, anchor_xyz,
                   funnel_radius_m, max_lift_m, contact_xy):
    [...]
    parsed = _parse_action_14d(raw_item)
    if parsed is None:
        return None, None, "invalid_action"
    [...]
    for side in ARMS:
        [...]
        cmd_jaw[side] = float(np.clip(raw_jaw, 0.0, 1.0))
        q_prop = parsed[_ARM_SLICES[side]].copy()
        if bool(np.any(q_prop < LOWER_LIMITS - _LIMIT_EPS)) \
                or bool(np.any(q_prop > UPPER_LIMITS + _LIMIT_EPS)):
            return None, None, "joint_limits"
        q_clamped = np.clip(q_prop, LOWER_LIMITS, UPPER_LIMITS)
        if float(np.max(np.abs(q_clamped - live_q[side]))) \
                > self.max_joint_delta_rad:
            return None, None, "joint_jump"
        if side in opening_limits and cmd_jaw[side] \
                > float(opening_limits[side]) + _RELEASE_TOL:
            return None, None, "unexpected_open"
        cmd_q[side] = q_clamped
    [...]
    for idx in range(1, segments + 1):
        frac = idx / segments
        q_interp = {side: live_q[side] + frac
                    * (cmd_q[side] - live_q[side])
                    for side in ARMS}
        clr = bimanual_clearance(
            kin, q_interp["left"], q_interp["right"])
        if bool(clr["colliding"]) or \
                float(clr["clearance_m"]) < self.min_clearance_m:
            return None, None, "self_collision"
        for side in active_arms:
            surf_ok, _ = kin.surface_clearance_ok(
                side, q_interp[side], support_z=support_z)
            if not surf_ok:
                return None, None, "table_collision"
            pt_xyz = _arm_grasp_xyz(
                self._engine, side, q_interp[side])
            [...]
            swept_pts[side].append(pt_xyz)
    for side in active_arms:
        hang_m, radius_m = self._engine.motion.held_envelope(side)
        chk = self._engine.world4d.check_swept_path(
            swept_pts[side], held_hang_m=hang_m,
            held_radius_m=radius_m, exempt_endpoints_m=0.0)
        if not chk.get("clear", True):
            conflicts = chk.get("conflicts") or []
            [...]
            if non_target or not conflicts:
                return None, None, "obstacle_collision"
    [...]
    return cmds, next_q14, None
\end{lstlisting}
\end{excerpt}

\paragraph{Dry run before execution.}
\cref{box:propose} shows \texttt{propose}, which screens the actions of a chunk one after another without moving the robot. It reports how many of them pass and why the first rejected one fails, so the program can decide whether to use the chunk at all.

\begin{excerpt}{Dry run of a chunk from the 4D WAM}{box:propose}
\begin{lstlisting}[style=python]
def propose(self, instruction="", *, arms=None, max_steps=8,
            funnel_radius_m=None, max_lift_m=None,
            contact_target_xyz=None):
    """Dry-run screen up to ``max_steps`` predicted actions
    without advancing ticks."""
    [...]
    actions, err = self._fetch_actions(
        obs, start_q14, instruction)
    [...]
    sim_q = start_q14.copy()
    valid_steps = 0
    veto_reason = None
    for raw_item in actions[:horizon]:
        _, next_q, reason = self._screen_action(
            raw_item, obs, sim_q, active_arms=active, [...])
        if reason is not None or next_q is None:
            veto_reason = reason or "invalid_action"
            break
        sim_q = next_q
        valid_steps += 1
    [...]
    vetoed = veto_reason is not None
    ok = valid_steps > 0 and not vetoed
    return {
        "ok": ok,
        "status": "ok" if ok else "vetoed",
        "valid_steps": valid_steps,
        [...]
        "vetoed": vetoed,
        "veto_reason": veto_reason,
    }
\end{lstlisting}
\end{excerpt}

\paragraph{Execution under live checks.}
\cref{box:act} shows \texttt{act}, which executes a chunk. Each action is screened again on the latest measurement before it is sent to the robot. After each step, the code measures the arms and stops if they drift beyond the allowed region, if a held object is lost, or if an arm stalls. The returned status tells the program how many steps were executed and why execution ended.

\begin{excerpt}{Executing a chunk from the 4D WAM}{box:act}
\begin{lstlisting}[style=python]
def act(self, instruction="", *, arms=None, max_steps=8,
        allow_release=False, funnel_radius_m=None,
        max_lift_m=None, contact_target_xyz=None):
    """Fetch one proposal and step each action after live
    re-screening, aborting on risk."""
    [...]
    actions, err = self._fetch_actions(
        start_obs, start_q14, instruction)
    [...]
    try:
        for raw_item in actions[:horizon]:
            cur_obs = self._engine.obs
            cur_q14 = _live_q14(cur_obs)
            cmds, _, reason = self._screen_action(
                raw_item, cur_obs, cur_q14,
                active_arms=active, [...])
            if reason is not None or cmds is None:
                veto_reason = reason or "invalid_action"
                status = ("vetoed" if steps_run == 0
                          else "partial_vetoed")
                break
            [...]
            next_obs = self._engine.executor.step(cmds)
            steps_run += 1
            [...]
            drift_reason = None
            for side in active:
                meas_xyz = _arm_grasp_xyz(
                    self._engine, side, last_valid_q[side])
                if funnel_radius_m is not None and float(
                        np.linalg.norm(meas_xyz - anchor_xyz[side])
                        ) > float(funnel_radius_m):
                    drift_reason = "spatial_funnel_exceeded"
                    break
                [...]
            if drift_reason is not None:
                status = "drift_aborted"
                veto_reason = drift_reason
                break
            if not allow_release:
                [...]
                if dropped_arms:
                    status = "dropped"
                    veto_reason = "payload_dropped"
                    break
            [...]
            if stalled_hit:
                status = "stalled"
                break
    finally:
        [...]
    return {
        "ok": steps_run > 0 and status == "ok",
        "status": status,
        "steps_executed": steps_run,
        [...]
        "veto_reason": veto_reason,
    }
\end{lstlisting}
\end{excerpt}

\begin{table*}[!t]
\centering
\footnotesize
\caption{\textbf{Results for each task.} Success rate (SR) and score are reported in percent, and time is the mean per episode in seconds on the test layouts. As in \cref{tab:main,tab:cost}, the overall average weights the four dimensions equally for SR and score, and all episodes equally for time. Generalization tasks are averaged over their standard and randomized settings.}
\label{tab:tasks}\label{sec:supp-tasks}
\begin{tabular*}{\textwidth}{@{\hspace{\tabcolsep}\extracolsep{\fill}}lrrrrrrrr}
\toprule
\multirow{2}{*}[-3pt]{\textbf{Task}} & \multicolumn{2}{c}{\textbf{4D WAM}} & \multicolumn{3}{c}{\textbf{E5prit-RUA}} & \multicolumn{3}{c}{\textbf{E5prit-RSI}} \\ \cmidrule(lr){2-3}\cmidrule(lr){4-6}\cmidrule(lr){7-9}
& SR & Score & SR & Score & Time (s) & SR & Score & Time (s) \\
\midrule
\TableGroup{9}{Generalization}
arrange largest number & 15 & 30.2 & 100 & 100 & 639 & 98 & 98.1 & 109 \\
fold clothes & 45 & 47 & 100 & 100 & 775 & 92 & 93.6 & 96 \\
hang mugs & 0 & 6.5 & 100 & 100 & 1013 & 86 & 91.6 & 116 \\
make toast & 0 & 10 & 100 & 100 & 1026 & 82 & 83.5 & 312 \\
pack objects into box & 0 & 9 & 60 & 72.5 & 1300 & 66 & 76.9 & 181 \\
pour liquid into cup & 45 & 45 & 100 & 100 & 677 & 96 & 96 & 30 \\
push T & 0 & 0 & 100 & 100 & 744 & 100 & 100 & 26 \\
sort nesting dolls & 15 & 15 & 100 & 100 & 945 & 98 & 98 & 81 \\
stack blocks & 80 & 81.5 & 100 & 100 & 645 & 100 & 100 & 58 \\
stack bowls & 30 & 35.2 & 100 & 100 & 821 & 96 & 96.6 & 102 \\
store laptop and headphones & 10 & 23 & 100 & 100 & 1204 & 90 & 92.8 & 141 \\
sweep blocks & 0 & 0 & 100 & 100 & 838 & 44 & 44 & 155 \\
\addlinespace[2pt]
\textbf{Average} & \textbf{20.00} & \textbf{25.21} & \textbf{96.67} & \textbf{97.71} & \textbf{886} & \textbf{87.33} & \textbf{89.26} & \textbf{117} \\
\midrule
\TableGroup{9}{Long-horizon}
classify objects & 20 & 27 & 100 & 100 & 764 & 98 & 98.8 & 143 \\
fill egg holder & 0 & 2 & 50 & 67 & 859 & 84.1 & 88.8 & 66 \\
fill pen holder & 20 & 34.5 & 100 & 100 & 930 & 84 & 91.4 & 137 \\
make kong & 70 & 70 & 100 & 100 & 882 & 100 & 100 & 72 \\
organize table & 0 & 60 & 100 & 100 & 1038 & 60 & 87 & 161 \\
play stacking toy & 0 & 1 & 100 & 100 & 1005 & 98 & 99.2 & 188 \\
play tic tac toe & 0 & 8 & 100 & 100 & 669 & 100 & 100 & 253 \\
put bottles into dustbin & 70 & 79 & 100 & 100 & 543 & 98 & 98.8 & 92 \\
\addlinespace[2pt]
\textbf{Average} & \textbf{22.50} & \textbf{35.19} & \textbf{93.75} & \textbf{95.88} & \textbf{836} & \textbf{90.26} & \textbf{95.49} & \textbf{139} \\
\midrule
\TableGroup{9}{Precision}
build tower & 40 & 58 & 100 & 100 & 911 & 100 & 100 & 106 \\
deposit coin & 0 & 6 & 100 & 100 & 561 & 98 & 98.4 & 35 \\
fasten screws & 0 & 22 & 100 & 100 & 1032 & 100 & 100 & 381 \\
insert key & 0 & 13.5 & 100 & 100 & 887 & 98 & 98.3 & 31 \\
insert tubes & 50 & 68 & 100 & 100 & 570 & 96 & 97.6 & 83 \\
play xylophone & 0 & 0 & 80 & 80 & 711 & 100 & 100 & 36 \\
plug in charger & 10 & 10 & 100 & 100 & 709 & 100 & 100 & 25 \\
pour balls into vase & 50 & 50 & 100 & 100 & 937 & 98 & 98 & 106 \\
\addlinespace[2pt]
\textbf{Average} & \textbf{18.75} & \textbf{28.44} & \textbf{97.50} & \textbf{97.50} & \textbf{790} & \textbf{98.75} & \textbf{99.03} & \textbf{100} \\
\midrule
\TableGroup{9}{Memory}
cover blocks & 100 & 100 & 100 & 100 & 434 & 100 & 100 & 167 \\
imitate sorting sequence & 0 & 1 & 100 & 100 & 898 & 78 & 79.9 & 272 \\
match and pick from conveyor & 80 & 80 & 100 & 100 & 698 & 92 & 92 & 89 \\
press by number & 100 & 100 & 100 & 100 & 519 & 100 & 100 & 136 \\
swap T & 30 & 30 & 100 & 100 & 450 & 100 & 100 & 32 \\
swap blocks & 30 & 30 & 100 & 100 & 555 & 100 & 100 & 71 \\
\addlinespace[2pt]
\textbf{Average} & \textbf{56.67} & \textbf{56.83} & \textbf{100.00} & \textbf{100.00} & \textbf{592} & \textbf{95.00} & \textbf{95.32} & \textbf{128} \\
\midrule
\multicolumn{9}{>{\columncolor{TableTint}}l}{} \\[-\normalbaselineskip]
\textbf{Overall average} & \textbf{29.48} & \textbf{36.42} & \textbf{96.98} & \textbf{97.77} & \textbf{800} & \textbf{92.83} & \textbf{94.78} & \textbf{120} \\
\bottomrule
\end{tabular*}

\end{table*}

\end{document}